\documentclass[pdflatex,sn-basic,Numbered,iicol]{sn-jnl}
\usepackage{graphicx}
\usepackage{amsmath,amssymb,amsfonts}
\usepackage{amsthm}
\usepackage{booktabs}
\usepackage{xcolor}
\usepackage{algorithm}
\usepackage{algpseudocode}
\theoremstyle{thmstyleone}
\newtheorem{proposition}{Proposition}
\DeclareMathOperator{\diag}{diag}
\newcommand{\E}{\varepsilon}
\newcommand{\St}{\widetilde{\Sigma}}
\newenvironment{widefigure}[1][t]{\begin{figure*}[#1]}{\end{figure*}}
\newenvironment{widetable}[1][t]{\begin{table*}[#1]}{\end{table*}}
\newcommand{\colfig}[1]{\includegraphics[width=\columnwidth]{#1}}
\hypersetup{pdftitle={DUEL{:} multiclass feature selection for nearest-neighbour classifiers with one error account per class pair},pdfauthor={Mohamed Alimoussa, Amal El Kaid}}

\begin{document}

\title[DUEL: one error account per class pair]{DUEL: multiclass feature selection for nearest-neighbour classifiers with one error account per class pair}

\author*[1]{\fnm{Mohamed} \sur{Alimoussa}}\email{malimoussa@insa-toulouse.fr}
\author[2]{\fnm{Amal} \sur{El Kaid}}
\affil*[1]{\orgdiv{Institut Cl\'ement Ader (ICA)}, \orgname{Universit\'e de Toulouse}, \orgaddress{\city{Toulouse},
\postcode{31000}, \country{France}}}
\affil[2]{\orgdiv{LIMOS}, \orgname{Universit\'e Clermont Auvergne}, \orgaddress{\city{Clermont-Ferrand},
\country{France}}}

\abstract{Feature selection criteria usually judge a feature by one aggregate over the classes. With many classes, this aggregate is dominated by pairs already separated, while a nearest-neighbour classifier errs on the few still confused. We present DUEL, a forward selector for nearest-neighbour classifiers with one error account per class pair. Each account holds the saturating two-class Gaussian error of its pair, so new features are credited where pairs remain confused; their mean is a classical Bayes-error bound. DUEL makes it usable in high dimension with two estimates: a pooled covariance whose correlations enter at half strength, suited to a classifier that sums coordinate-wise distances, and a term for correlations that differ between classes. Its hybrid version, DUEL-H, lets the cross-validated classifier choose the subset size. Design choices used nine development datasets; claims rest on fourteen held-back datasets (2 to 476 classes, up to 49,151 features), evaluated once under a protocol fixed in advance against 21 selectors sharing classifier, cross-validation and size rule. DUEL-H had the highest mean accuracy of the 22 hybrids, significantly above 8 of them; its lead over the median hybrid, positive on every dataset, did not grow with the number of classes, contrary to our prediction. The filter, DUEL-F, was significantly more accurate than 17 of the 18 other filters and tied with a Jeffries--Matusita selector given DUEL's covariance estimate; with class covariances it was 1.4 points below DUEL-F. The gain thus comes from the saturating accounts and the covariance estimate, not the form of the bound.}


\maketitle

\section{Introduction}
\label{sec:intro}

Many recognition problems describe a sample by thousands of features and classify it with a nearest-neighbour rule.
Colour texture analysis is one: banks of local binary patterns, co-occurrence statistics and filter responses,
computed in several colour spaces \cite{alimoussa2019compact}, reach $10^3$ to $10^4$ dimensions and are classified by
the 1-nearest-neighbour rule with the L1 distance (L1 1-NN)
\cite{maenpaa2004classification,porebski2013supervised,alimoussa2022chmcs}. The
gene-expression and face benchmarks of the feature selection literature have the same shape, thousands of features
for tens to hundreds of samples \cite{li2017feature}. A nearest-neighbour rule has no weights to silence a useless
feature: every feature adds its noise to every distance. Selection therefore decides accuracy, not only cost. On the
development data of this paper, the L1 1-NN reaches 80.6\,\% with all the features and 86.6\,\% with about 85
features chosen by the method presented here.

Most selection criteria judge a feature by one aggregate over the classes: a mutual information with the label, an
$F$ statistic, the trace of a scatter matrix. Yet with $C$ classes the classifier must settle $C(C-1)/2$ pairs of
classes, and its errors come from the few pairs that remain confused. An aggregate that adds up separations keeps
rewarding the pairs that are already far apart, the more so as classes multiply: with the 476 classes of the largest
dataset used here there are 113,050 pairs.
Linear feature extraction knows this as the class separation problem
\cite{loog2001multiclass,tao2009geometric,bian2011max}. Remote sensing met it in feature selection decades ago and
answered with criteria computed pair by pair: the Jeffries--Matusita (JM) distance, which saturates as two classes
separate \cite{swain1978remote,bruzzone1995extension}, and a sum of pairwise bounds on the Bayes error
\cite{bruzzone1998simple,bruzzone2000technique}. These criteria were designed for Gaussian classifiers of a few
land-cover classes, and recent selection benchmarks do not include them \cite{bommert2020benchmark,li2017feature}.

Carrying a pairwise criterion over to thousands of features, few samples per class and a nearest-neighbour rule
raises three difficulties. First, the separation of two classes is a Mahalanobis distance. Its covariance cannot be
estimated class by class, and a full pooled estimate rewards features that a nearest-neighbour rule cannot use: a
feature that shares only noise with a selected one lets a linear classifier subtract that noise, but it adds noise to
a sum of coordinate-wise distances. Second, class means miss features that separate two classes only jointly. Third,
the number of features must be chosen, and any choice made with the classifier's own accuracy inherits the optimism
of that estimate \cite{ambroise2002selection,reunanen2003overfitting,cawley2010over}.

This paper presents DUEL, named after the view that every pair of classes is a duel to be settled. DUEL is a forward
selector that keeps one error account per class pair and minimises their mean, the pairwise bound on the Bayes
error. Because the error of a pair saturates, a feature earns credit only where pairs are still confused
(Fig.~\ref{fig:overview}). The accounts are estimated with a pooled covariance whose correlations enter at half
strength, and a second term credits a candidate whose correlation with a selected feature differs between the two
classes of a pair. DUEL-F is the resulting filter. DUEL-H, a hybrid, traces the same ranking and asks the
cross-validated classifier only to choose its length and to arbitrate a rare binary decision.

\begin{widefigure}
  \centering
  \includegraphics[width=\textwidth]{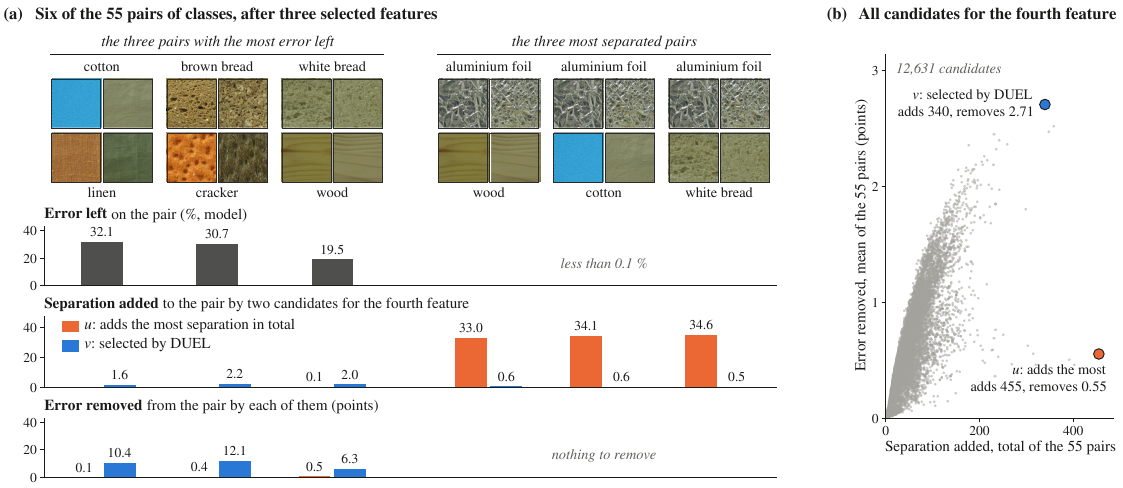}
  \caption{The idea of DUEL on real data: the choice of the fourth feature on KTH-TIPS2-b \cite{caputo2005class},
  a development dataset (training part of one replicate: 2,375 images of 11 materials, two physical samples of
  each, described by the handcrafted bank of 13,011 features). DUEL credits a candidate feature with the error that
  it would remove from each pair of classes, not with the separation that it would add. (a) Six of the 55 pairs
  after three selected features (a GLCM homogeneity, the mean of the V channel and the mean response of a Gabor
  filter); each block shows one image of each physical sample of the two classes. The error left on a pair is
  given by a model from the separation gathered so far, the account of the pair. Candidate $u$ (an OCLBP bin),
  which would add the most separation in total, gives 33 to 35 units to each of the three most separated pairs, where less than
  0.1\,\% of error is left, and removes less than 0.1 point there. Candidate $v$ (a CLBP bin), which DUEL selects,
  gives only
  1.6 units to cotton and linen and removes 10.4 points of their 32.1\,\% of error. (b) Over the 55 pairs, $u$
  adds 455 units and removes 0.55 point on average, which ranks it 5,976th of the 12,631 candidates; $v$ adds 340
  units and removes 2.71 points. The step is repeated with the updated accounts, and in DUEL-H the cross-validated
  nearest-neighbour classifier chooses the number of features (Section~\ref{sec:hybrid}). The errors are those of
  the model on the training part, not measured errors.}
  \label{fig:overview}
\end{widefigure}

We separated design from judgement. Every choice was made on nine development datasets. The method, its constants
and its code were then frozen, the analysis was written down, and fourteen held-back datasets were evaluated once
\cite{nosek2018preregistration}, with 21 competitors treated alike: the same classifier, the same cross-validation,
and the same size rule for every ranking. The outcome was mixed, and we report it as the protocol prescribed. DUEL-H had the
highest mean accuracy of the 22 hybrids, and DUEL-F was significantly more accurate than 17 of the 18 other filters.
The exception is instructive: a JM selector to which we had given DUEL's covariance estimate tied with DUEL-F,
whereas the same selector with class covariances was 1.4 points less accurate than DUEL-F. Two parts of DUEL, the term for
class-dependent correlations and the classifier-checked pair starts of DUEL-H, made no measurable difference on these
data, and the lead we had predicted to grow with the number of classes did not.

The contributions are the following.
\begin{itemize}
  \item DUEL, a selector for nearest-neighbour classifiers that minimises the pairwise Bayes-error bound of Bruzzone
  and Serpico with estimates that remain usable with $10^4$ features, few samples per class and $10^5$ class pairs
  (Section~\ref{sec:method}).
  \item A comparison with 21 selectors on fourteen held-back datasets, under one protocol fixed before the run
  (Sections~\ref{sec:protocol} and~\ref{sec:results}).
  \item An account of where the accuracy comes from: the saturating pair accounts and the covariance estimate carry
  it; the form of the bound, the partner term and the pair starts do not (Section~\ref{sec:components}).
  \item Evidence on evaluation practice: the subset-size rule changes every selector's accuracy and must be shared,
  and the cross-validated accuracy used to choose a size overstated the test accuracy, most of all for a wrapper
  (Section~\ref{sec:cv}).
  \item The code, the protocol with its record of changes, and every result, released with the paper.
\end{itemize}

\section{Related work}
\label{sec:related}

\paragraph{Aggregate criteria}
Filters score features without the classifier, wrappers with it, and embedded methods read the scores from a trained
model \cite{guyon2003introduction,kohavi1997wrappers,theng2024survey}. Most filters reduce the class structure to one
number per feature or subset: the Fisher score, the trace of scatter matrices optimised by sequential searches
\cite{whitney1971direct,pudil1994floating}, and the mutual-information criteria mRMR, JMI and CMIM
\cite{peng2005feature,yang1999data,fleuret2004fast,brown2012conditional}. CSFS belongs to this line: it clusters correlated features before a sequential search on the trace criterion
\cite{alimoussa2021csfs,alimoussa2022chmcs}. Other families measure dependence with kernels
\cite{yamada2014high,climente2019block}, remove redundant features by symmetric uncertainty
\cite{yu2004efficient,song2013fast}, or rank by the weights of a model: random forests \cite{breiman2001random},
L1-penalised logistic regression \cite{tibshirani1996regression} and correlation-adjusted
$t$-scores \cite{zuber2009gene,ahdesmaki2010feature}.

Recent work extends each line. Information-based criteria reach higher-order dependencies \cite{souza2022hocmim},
weigh relevance, redundancy, complementarity and interaction together \cite{wan2022r2ci}, measure dependence with
copulas \cite{lall2021copula} or lower their cost with low-precision arithmetic \cite{moran2025lowprecision}.
Forward selection by orthogonal least squares maximises the canonical correlation with the labels
\cite{zhang2022ols}, and feature clustering has been combined with niching differential evolution
\cite{wang2023clustering}. Embedded selection now uses kernelised multi-class support vector machines
\cite{guo2021kernelized}, $\ell_p$ quasi-norms \cite{carrasco2026sparse} and neural networks: stochastic gates relax
the count of selected features \cite{yamada2020stg}, LassoNet lets a feature enter the network only while its linear
connection is active \cite{lemhadri2021lassonet}, Sequential Attention selects greedily with attention weights
\cite{yasuda2023sequential}, and an information-bottleneck objective can be optimised through a feature mask
\cite{zhang2025ibfs}; such selectors have been benchmarked on tabular data \cite{cherepanova2023benchmark}.

\paragraph{Selectors built for nearest neighbours}
The Relief family weighs a feature by how it separates each sample from its nearest neighbours of other classes
\cite{kononenko1994estimating,robnik2003theoretical,urbanowicz2018benchmarking}; margin-based methods and
neighbourhood component feature selection (NCFS) optimise a smooth surrogate of the leave-one-out error
\cite{gilad2004margin,sun2010local,yang2012neighborhood}, and a recent criterion selects forward on an average
sample-weighted margin \cite{gao2026margin}. These methods are local and handle many
classes naturally, but they estimate one weight per feature from individual neighbours, which is noisy when classes
hold a few samples.

\paragraph{Pairwise and worst-case criteria}
Remote sensing has long selected spectral bands with the mean JM distance over class pairs
\cite{swain1978remote,bruzzone1995extension} and with an upper bound on the Bayes error that sums two-class errors
\cite{bruzzone1998simple,bruzzone2000technique}, searched by dedicated algorithms \cite{serpico2001new}. JM rankings of
single features have also been applied to general multiclass data \cite{sen2022effective}, and
pairwise-class scores have been combined with all-class ones \cite{frpa2011}. Class overlap also enters a recent
separability index for imbalanced data \cite{pan2026overlap}. Worst-case criteria follow only the
least separated pair \cite{liao2019worst}, as max--min discriminant analysis does for extraction \cite{bian2011max},
where the dominance of well-separated pairs is known as the class separation problem
\cite{loog2001multiclass,tao2009geometric}. DUEL's objective is the bound of Bruzzone and Serpico. What it adds is the
estimation of the pair separations for a nearest-neighbour rule in high dimension.

\paragraph{Covariance estimates}
Regularising class covariances towards a pooled or a diagonal matrix is standard when samples are few
\cite{friedman1989regularized,hoffbeck1996covariance}, and analytic shrinkage intensities minimise the estimation
error \cite{schafer2005shrinkage}. DUEL shrinks for a second reason, the mismatch between a Mahalanobis metric and a
classifier that cannot rotate its feature space (Section~\ref{sec:estimate}).

\paragraph{Subset size and honest evaluation}
Choosing features and estimating accuracy on the same samples biases the estimate
\cite{ambroise2002selection,cawley2010over}, and intensive searches overfit their own criterion
\cite{reunanen2003overfitting,loughrey2005overfitting}. Comparisons over several datasets call for rank-based tests
\cite{demsar2006statistical} or their Bayesian counterparts \cite{benavoli2017time}. Selectors have also been judged by
the reproducibility of the features they keep \cite{georges2020reproducibility}, and the stability of a selected set
under resampling has a principled estimator \cite{nogueira2018stability}. Large benchmarks have compared
dozens of filters, none of them pairwise \cite{bommert2020benchmark,li2017feature}. We add the pairwise criteria to
such a comparison and fix its analysis before the data are opened \cite{nosek2018preregistration}.

\section{DUEL}
\label{sec:method}

\subsection{Setting}
The training set holds $n$ samples $x_i\in\mathbb{R}^d$ with labels $y_i\in\{1,\dots,C\}$. Every feature is
standardised with the training mean and standard deviation. The classifier is the 1-NN rule with the L1 distance on
the selected features $S$. A \emph{pair} $p=(a,b)$, $a<b$, is a pair of classes; there are $P=C(C-1)/2$ of them. We
write $\mu_c$ for the mean of class $c$, $n_c$ for its size and $\delta_p=\mu_a-\mu_b$.

\subsection{One saturating account per class pair}
\label{sec:accounts}
For two classes with Gaussian densities, a common covariance and equal priors, the Bayes error is
\begin{equation}
  \E(D)=\Phi\bigl(-\tfrac12\sqrt{D}\bigr),
  \label{eq:pairerror}
\end{equation}
where $\Phi$ is the standard normal distribution function and $D$ the squared Mahalanobis distance between the two
means \cite{fukunaga1990introduction}. With $C$ equiprobable classes, a union bound over the rivals of each class
gives the multiclass Bayes error $P_e\le\frac{2}{C}\sum_{p}\E(D_p)$, the bound that Bruzzone and Serpico proposed as a
selection criterion \cite{bruzzone1998simple,bruzzone2000technique}. DUEL keeps one \emph{account} $D_p(S)$ per pair,
the separation that the selected features have accumulated for it, and minimises the mean pair error
\begin{equation}
  J(S)=\frac1P\sum_{p}\E\bigl(D_p(S)\bigr)
  \label{eq:objective}
\end{equation}
by forward selection. If adding a candidate $f$ would raise the account of pair $p$ by a gain $g_p(f)\ge 0$
(Sections~\ref{sec:estimate} and~\ref{sec:partner}), the candidate's score is the decrease of $J$,
\begin{equation}
  \Delta(f)=\frac1P\sum_{p}\Bigl[\E(D_p)-\E\bigl(D_p+g_p(f)\bigr)\Bigr].
  \label{eq:score}
\end{equation}
The best candidate is selected and its gains are added to the accounts.

What matters in \eqref{eq:score} is that $\E$ saturates (Fig.~\ref{fig:accounts}a). In the three-class example of
the figure, a feature that adds 20 to the accounts of two pairs already at $D=16$ lowers the mean pair error by
1.4 points, whereas a feature that adds 4 to the account of a pair at $D=0.5$ lowers it by 7.2 points. A criterion
that sums separations, such as the trace criterion or a sum of Fisher ratios, prefers the first feature by ten to one.
The JM distance saturates too: for a common covariance it amounts to the pair error $\frac12 e^{-D/8}$, the
Bhattacharyya bound on \eqref{eq:pairerror} \cite{kailath1967divergence,swain1978remote}. On real data the effect is
strong. On ISOLET, a development dataset with 26 classes, the accounts close one after another
(Fig.~\ref{fig:accounts}b), and from the second to the fortieth feature the tenth of the pairs that were most
confused brought on average 82\,\% of the credit of the selected feature, against 7\,\% if the same gains had simply
been summed (Fig.~\ref{fig:accounts}c).

\begin{widefigure}
  \centering
  \includegraphics[width=\textwidth]{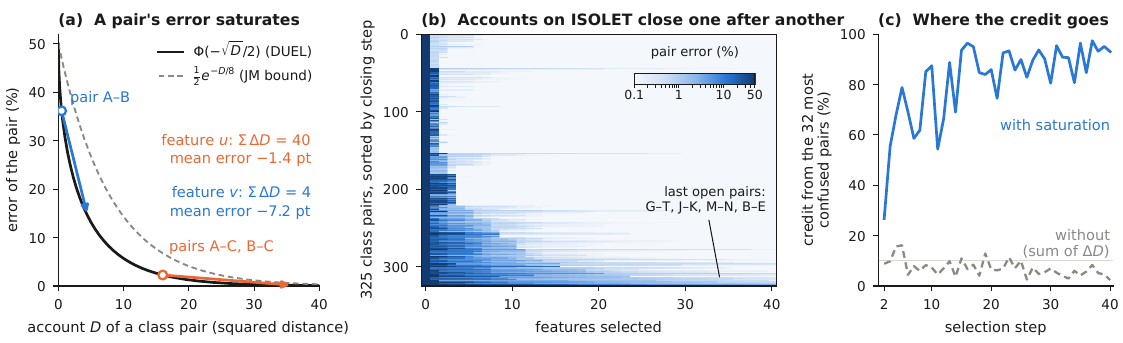}
  \caption{The principle of DUEL. (a) The error of a class pair saturates as its account $D$ grows (solid: the
  form used by DUEL; dashed: the Jeffries--Matusita form). In a three-class example, feature $u$ adds 20 to two
  accounts that are already large and feature $v$ adds 4 to the account of the confused pair: a sum of separations
  prefers $u$, the mean pair error prefers $v$. (b) Pair errors of the 325 class pairs of ISOLET (development data,
  training part) as DUEL-F selects 40 features. (c) Share of each selected feature's credit that comes from the 32
  pairs most confused before the step, with saturation (Eq.~\ref{eq:score}) and for the plain sum of the same
  gains.}
  \label{fig:accounts}
\end{widefigure}

\subsection{Estimating separations for a nearest-neighbour rule}
\label{sec:estimate}
Class covariances cannot be estimated with a few samples per class, and their use would need memory proportional to
the number of pairs times the number of selected features times $d$. DUEL therefore uses one pooled within-class
covariance $W$, with $n-C$ degrees of freedom, and regularises it as
\begin{equation}
  \begin{split}
  \St&=s\,W+(1-s)\diag(W)+\eta I,\\
  &\qquad s=\tfrac12,\quad \eta=10^{-3}.
\end{split}
  \label{eq:shrunk}
\end{equation}
The \emph{correlation strength} $s$ multiplies every covariance between two different features; the ridge $\eta$
protects features with almost no within-class variance. Given the selected set $S$, the class-mean gain of a
candidate $f$ on pair $p$ is the squared difference of its class means after regression on $S$, over its residual
variance:
\begin{equation}
  m_p(f\mid S)=\frac{\bigl(\delta_{pf}-\St_{fS}\St_{SS}^{-1}\delta_{pS}\bigr)^2}
                    {\St_{ff}-\St_{fS}\St_{SS}^{-1}\St_{Sf}}.
  \label{eq:meangain}
\end{equation}

\begin{proposition}
\label{prop:mahalanobis}
Let $f_1,\dots,f_k$ be selected in this order and $S_t=\{f_1,\dots,f_t\}$. Then
$\sum_{t=1}^{k} m_p(f_t\mid S_{t-1})=\delta_{pS_k}^{\top}\St_{S_kS_k}^{-1}\delta_{pS_k}$.
\end{proposition}

\noindent The proof is the block-inverse identity applied $k$ times (Supplementary Section~S1). With the class-mean
gains alone, an account is thus the squared Mahalanobis distance of its pair under $\St$, and DUEL is a greedy
minimiser of the bound \eqref{eq:objective} for the model of \eqref{eq:pairerror}. Only the columns of $\St$ that
belong to selected features are ever computed, one per step; no $d\times d$ matrix is formed.

\begin{figure}[t]
  \centering
  \colfig{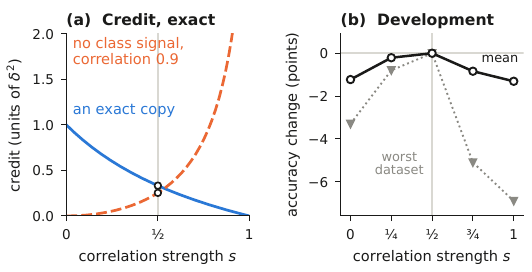}
  \caption{Correlations at half strength. (a) Credit given by Eq.~\eqref{eq:meangain} to two candidates, in units of
  the squared class difference $\delta^2$ of the selected feature they are compared with, as a function of the
  correlation strength $s$; the dashed curve reaches 4.3 at $s=1$. (b) Development data: change of the mean accuracy
  (15 configurations, mean over 5 to 60 features) and of the worst dataset when $s$ moves away from $\frac12$.}
  \label{fig:half}
\end{figure}

\paragraph{Why half strength}
With $s=1$, the choice implicit in sequential searches on scatter matrices, \eqref{eq:meangain} is the gain of a
linear discriminant. Consider one selected feature with class difference $\delta$ and unit variance
(Fig.~\ref{fig:half}a). An exact copy of it is correctly worth nothing. But a feature with no class difference that
is correlated 0.9 with it receives $4.3\,\delta^2$, more than the selected feature itself, because a linear rule
could subtract the noise the two share. A nearest-neighbour rule on L1 distances cannot subtract; to it this feature
is only noise. With $s=0$ the opposite error occurs: the copy is paid in full, again and again. At $s=\frac12$ the
copy receives $\delta^2/3$ and the noise-sharing feature $0.25\,\delta^2$.
The development data agree (Fig.~\ref{fig:half}b). Relative to $s=\frac12$, the mean accuracy fell by 1.3 points at
$s=1$, with a worst dataset at $-6.9$ points (TOX-171, 85 training samples), and by 1.2 points at $s=0$;
$s=\frac14$ was within 0.2 point. An analytic shrinkage intensity \cite{schafer2005shrinkage} lost 0.4 point: it
nearly vanishes when samples are many (0.003 to 0.03 on the large datasets), where halving still helped. The
shrinkage of \eqref{eq:shrunk} is therefore less a remedy for estimation noise than a match to the classifier. The
value $\frac12$ is measured, not derived; it was fixed on the development data and is the same for every dataset.

\subsection{Features that separate only together}
\label{sec:partner}
Two features can separate two classes through a correlation that differs between them, although neither shows a
difference of means. For a candidate $f$ and a selected feature $u$, let $r_a$ and $r_b$ be their correlations
inside the two classes of pair $p$, and $\bar r=(r_a+r_b)/2$. DUEL credits
\begin{equation}
\begin{split}
  T_p(f,u)=\Bigl[&4\ln(1-\bar r^{2})-2\ln(1-r_a^{2})\\
                 &-2\ln(1-r_b^{2})\\
                 &-\kappa\,(1+\bar r^{2})(w_a+w_b)\Bigr]_{+}.
\end{split}
  \label{eq:partner}
\end{equation}
The logarithms are eight times the Bhattacharyya distance between two standardised bivariate Gaussians that differ
only in their correlation, which puts them on the scale of $D$ (the class-mean part of that distance is $D/8$). The
last term removes what sampling noise alone would produce when the two correlations are equal. Each class
correlation is first shrunk towards the pooled one with the weight of $\nu_0=10$ samples,
$\lambda_c=\nu_0/(\nu_0+n_c-1)$; then $w_c=(1-\lambda_c)^2/(n_c-1)$ and $\kappa=1$ (derivation in Supplementary
Section~S2). The gain of a candidate is
\begin{equation}
  g_p(f)=m_p(f\mid S)+\frac{1}{|S|}\sum_{u\in S}T_p(f,u).
  \label{eq:gain}
\end{equation}
Adding this \emph{partner term} to the class-mean gain is a heuristic. Of the three forms tried on development data
(best partner, sum, average over the selected partners), only the average kept the gain without losing more than
0.5 point on any dataset (Supplementary Section~S4).

\subsection{DUEL-F}
Algorithm~\ref{alg:duel} gives the filter. Each step costs $O(Pd)$ operations for the scores, $O(nd)$ for one column
of $\St$ and the class correlations of the new feature, and $O(|S|^2d)$ for the regressions. Memory is $O(Pd)$,
for the gains and the running sum of partner terms.

\begin{algorithm}[t]
\caption{DUEL-F. Lines 3, 4 and 7 run over every pair $p$ and every candidate $f\notin S$.}
\label{alg:duel}
\begin{algorithmic}[1]
\Require standardised training set, list length $K$
\State compute $\mu_c$ and $\diag(W)$; \ $D_p\gets 0$; \ $\bar T_p(f)\gets 0$; \ $S\gets\emptyset$
\For{$t=1,\dots,K$}
  \State $g_p(f)\gets m_p(f\mid S)+\bar T_p(f)/\max(|S|,1)$ \hfill Eqs.~\eqref{eq:meangain}, \eqref{eq:gain}
  \State $f^\star\gets\arg\max_{f}\sum_{p}\bigl[\E(D_p)-\E(D_p+g_p(f))\bigr]$ \hfill Eq.~\eqref{eq:score}
  \State $D_p\gets D_p+g_p(f^\star)$; \ $S\gets S\cup\{f^\star\}$
  \State compute column $f^\star$ of $\St$ and the class correlations of $f^\star$
  \State $\bar T_p(f)\gets\bar T_p(f)+T_p(f,f^\star)$ \hfill Eq.~\eqref{eq:partner}
\EndFor
\State \Return the features in their order of selection
\end{algorithmic}
\end{algorithm}

\subsection{DUEL-H: the classifier decides only what statistics cannot}
\label{sec:hybrid}
DUEL-H adds two steps in which the cross-validated L1 1-NN on the training set is consulted.

\paragraph{Pair starts}
The partner term credits a candidate only for a partner that is already selected, so two features that carry no
signal alone are found only by chance. Before the search, DUEL-H therefore screens the feature pairs by their partner
evidence alone: a closed form keeps 10,000 pairs, the exact evidence keeps 200 of them, and those that do not exceed
the largest evidence found on a decoy copy of the training set, in which every feature is permuted within each
class, are discarded. At each step, the best remaining pair competes with the best single candidate. When half of the
pair's score exceeds the single score, the classifier arbitrates: the pair enters only if the cross-validated
accuracy with the pair exceeds the accuracy with the two best single candidates by more than two standard errors of
their paired difference (details in Supplementary Section~S3).

\paragraph{Subset size}
The ranking is traced to $K=\min(120,d)$ features. Because the L1 distance is a sum over features, the cross-validated
accuracy $a_k$ of all $K$ prefixes is obtained in one pass. DUEL-H keeps
\begin{equation}
  k^\star=\max\bigl\{k: a_k\ge a_{\max}-\sqrt{a_{\max}(1-a_{\max})/n_q}\bigr\},
  \label{eq:b1}
\end{equation}
the largest size whose accuracy is within one binomial standard error of the best, $n_q$ being the number of
validation queries. We call \eqref{eq:b1} rule B1. The usual one-standard-error rule keeps the \emph{smallest} such
model \cite{breiman1984classification}. For a nearest-neighbour rule whose folds hold only part of
a small training set, we found the opposite safer: on development data, B1 gained 0.6 point over the size of the
highest cross-validated accuracy, with 85 features instead of 56 on average.
B1 applies to any ranking and is not counted as part of DUEL's merit: in the experiments every competitor receives it.

\section{Experimental protocol}
\label{sec:protocol}

\subsection{Development data, freeze and held-back data}
DUEL was designed on nine \emph{development} datasets: three image sets, KTH-TIPS2-b \cite{caputo2005class}, the
colorectal histology tiles of Kather et al.\ \cite{kather2016multi} and USPtex \cite{backes2012color}, each described
by the three feature banks defined below, and six numerical sets (mfeat, ISOLET, HAR, madelon, lung and TOX-171)
\cite{kelly2023uci,li2017feature,guyon2004result}. Each was split into a training part and two test halves, and every
design choice used the first half. All development results quoted in this paper are of that kind and are labelled as
such. The method, its constants and its code were frozen with checksums on 16 November 2026; the protocol below was
made final on 17 November, and the held-back run took place on 18 November.

The fourteen \emph{held-back} datasets are listed in Table~\ref{tab:data}. Ten are high-dimensional benchmarks of
the scikit-feature repository \cite{li2017feature}, each with five stratified half--half splits. Four are colour
texture benchmarks with their published splits: NewBarkTex \cite{porebski2014newbarktex}, Outex-TC13
\cite{ojala2002outex}, ALOT \cite{burghouts2009material,cimpoi_alot_hf} and STex \cite{kwitt2011stex}. Each texture
dataset is described by three banks computed on $128\times128$ RGB images, prepared as in
\cite{alimoussa2026flexlbp}: a \emph{handcrafted} bank of 13,011 features from ten families of classical
descriptors, among them local binary patterns (LBP) \cite{ojala2002} with four of their variants, co-occurrence
statistics \cite{haralick1973textural} and Gabor responses; an \emph{LBP} bank of 114 features; and the 2,048 pooled
features of an ImageNet-trained \emph{ResNet-50} \cite{he2016resnet} (Supplementary Section~S5). One of the LBP
variants compares pixels of different colour channels \cite{maenpaa2004classification}; such codes between channels
generally improve texture classification when they are added to the codes within channels \cite{porebski2022color}.
None of the fourteen was used to design DUEL. Two qualifications apply. An earlier pilot had run eight of the
competitors (Fisher score, ReliefF, mRMR, JMI, CMIM, trace-SFS, CSFS, Soft-CSFS) on two banks of Outex-TC13 and
NewBarkTex under another protocol, and STex and ALOT joined the list when the method was frozen. We therefore say
that the held-back data were \emph{evaluated once}, not that they were never seen.

\begin{table}[t]
\centering
\caption{The fourteen held-back datasets. The selection benchmarks have five stratified half--half splits; the
texture datasets have their published split and three feature banks.}
\label{tab:data}
\footnotesize
\begin{tabular}{@{}lrrr@{}}
\toprule
Dataset & Classes & Train / test & Features \\
\midrule
\multicolumn{4}{@{}l}{\emph{Selection benchmarks}} \\
GISETTE & 2 & 3,500 / 3,500 & 5,000 \\
Prostate-GE & 2 & 51 / 51 & 5,966 \\
SMK-CAN-187 & 2 & 93 / 94 & 19,993 \\
CLL-SUB-111 & 3 & 54 / 57 & 11,340 \\
GLA-BRA-180 & 4 & 89 / 91 & 49,151 \\
warpPIE10P & 10 & 100 / 110 & 2,420 \\
Carcinom & 11 & 85 / 89 & 9,182 \\
Yale & 15 & 75 / 90 & 1,024 \\
COIL20 & 20 & 720 / 720 & 1,024 \\
ORL & 40 & 200 / 200 & 1,024 \\
\multicolumn{4}{@{}l}{\emph{Colour texture} (banks of 13,011, 114 and 2,048 features)} \\
NewBarkTex & 6 & 816 / 816 & three banks \\
Outex-TC13 & 68 & 680 / 680 & three banks \\
ALOT & 250 & 20,000 / 5,000 & three banks \\
STex & 476 & 3,808 / 3,808 & three banks \\
\bottomrule
\end{tabular}
\end{table}

\subsection{Common treatment}
Features are standardised with training statistics. The classifier is the L1 1-NN with the training part as gallery;
the test part serves only to measure the final accuracy. All cross-validation takes place inside the training part,
with five folds that are stratified, or made of whole source images on NewBarkTex, whose tiles come from shared
images. The validation queries are all training samples up to 3,000 (2,500 for the pair check) and a fixed random
sample of 2,500 beyond. Every selector returns a ranking of $K=\min(120,d)$ features.

\subsection{Selectors}
DUEL is compared with the 21 selectors of Table~\ref{tab:sel}, in two views. As \emph{filters}, the rankings are
evaluated at 5, 10, 20, 40, 60 and 120 features and summarised by the mean accuracy over 5 to 60 features. As
\emph{hybrids}, every ranking receives rule B1 on the same cross-validation, which gives 22 hybrids with DUEL-H; the
wrapper and the two subset filters, FCBF and FAST, enter this view only.

\begin{table}[t]
\centering
\caption{The 21 competitors. JM-pooled uses DUEL's covariance estimate \eqref{eq:shrunk}; JM-class mixes each class
covariance half and half with a pooled covariance shrunk by the analytic intensity \cite{schafer2005shrinkage}.}
\label{tab:sel}
\footnotesize
\begin{tabular}{@{}p{0.26\columnwidth}p{0.68\columnwidth}@{}}
\toprule
Family & Selectors \\
\midrule
Pairwise & JM-pooled, JM-class \cite{swain1978remote,bruzzone1995extension}; WDFS, UWDFS \cite{liao2019worst} \\
Aggregate & Fisher score \cite{gu2011generalized}; trace-SFS \cite{whitney1971direct}; CSFS \cite{alimoussa2021csfs};
Soft-CSFS (a variant of CSFS with a correlation penalty, Supplementary Section~S5); CAT score \cite{zuber2009gene,ahdesmaki2010feature} \\
Information & mRMR \cite{peng2005feature}; JMI \cite{yang1999data}; CMIM \cite{fleuret2004fast}; FCBF
\cite{yu2004efficient}; FAST \cite{song2013fast} \\
Neighbours & ReliefF \cite{kononenko1994estimating}; MultiSURF \cite{urbanowicz2018benchmarking}; NCFS with the L1
distance \cite{yang2012neighborhood} \\
Kernel, model & HSIC Lasso \cite{yamada2014high,climente2019block}; random-forest importance \cite{breiman2001random};
L1 logistic regression \cite{tibshirani1996regression} \\
Wrapper & forward selection on the cross-validated accuracy of the L1 1-NN \cite{kohavi1997wrappers} \\
\bottomrule
\end{tabular}
\end{table}

Two competitors are the nearest relatives of DUEL. \emph{JM-pooled} is forward selection on the mean pairwise JM
distance computed with DUEL's covariance estimate. It equals DUEL-F with the pair error $\frac12e^{-D/8}$ in place
of \eqref{eq:pairerror} and without the partner term, so that its comparison with DUEL-F is an ablation of these two
parts. \emph{JM-class} is the best of the JM versions with class covariances tried on development data; its memory
grows with the number of pairs times $K$ times $d$, and the protocol stated beforehand that it could not run on six
of the twelve texture banks.

Every competitor runs with the settings of its paper or reference implementation. None was tuned for this
comparison, with one exception that favours a competitor: fifteen versions of JM selection were tried on the
development data, and both the best version with class covariances and the version with DUEL's estimate were
registered. DUEL's constants were chosen on the development data. Nothing was chosen on held-back data. Deviations
forced by scale (row subsamples for NCFS, MultiSURF and HSIC Lasso; equal-frequency discretisation for the
information-based selectors) are listed in Supplementary Section~S5.

\subsection{Analysis fixed before the run}
\label{sec:registered}
Each dataset contributes one value per selector: the mean over its replicates and, for a texture dataset, over its
three banks. For each view, the protocol fixed a Friedman test over the selectors that ran on every dataset, a
two-sided Wilcoxon signed-rank test of DUEL against each competitor with Holm's correction within the view
\cite{demsar2006statistical,holm1979simple}, and three descriptive statistics: the mean rank, the largest shortfall
from the best selector on any dataset, and DUEL's wins, ties and losses (ties within 0.1 point). It also fixed the
wording of the claims: ``highest mean accuracy'' only if DUEL is first among the selectors that ran everywhere,
``better than'' only where the corrected $p$ is below 0.05. A prediction was fixed as well: the lead of DUEL-H
over the median of the other hybrids grows with the number of classes, tested by a one-sided Spearman correlation
over the datasets. The size of the highest cross-validated accuracy, instead of B1, was fixed as a sensitivity
analysis. We call \emph{registered} what this protocol fixed and \emph{exploratory} every analysis added after the
run. The protocol is a dated file whose checksum was recorded, with those of the code and the data, before the run;
it was not deposited with a third party. The file, the checksums and the record of its changes will be released with the code.

The run comprised 1,420 selector runs, 23 selectors on 62 dataset--bank--replicate combinations less the six
JM-class runs just mentioned, and no run failed. Four dated entries were added to the protocol after it was made
final, all before any held-back result existed: two scheduling changes, a correction of the launcher and a
correction of the analysis script for rankings shorter than $K$ (Supplementary Section~S5).

\paragraph{Use of AI tools} During the preparation of this work the authors used Claude (Anthropic) to write part of the code, to revise the text and to check the manuscript against the code and data. After using this tool, the authors reviewed and edited the content as needed and take full responsibility for the content of the publication.

\section{Results}
\label{sec:results}

All numbers in this section are test accuracies of the L1 1-NN on the held-back data, in percent, unless a result
is marked as development. Table~\ref{tab:main} holds the two registered views.

\begin{widetable}
\centering
\caption{Held-back results over the 14 datasets (test accuracy of the L1 1-NN, \%). \emph{Left}: filters, mean over
5, 10, 20, 40 and 60 features. \emph{Right}: hybrids, every ranking with size rule B1; $k$ is the mean number of
features kept. Rank: mean rank, 1 is best. Worst: largest shortfall from the best selector of the view on a single
dataset. W/T/L: datasets won, tied (within 0.1 point) and lost by DUEL-F (left) or DUEL-H (right) against the row.
$p$: Wilcoxon signed-rank test against DUEL, Holm-corrected within the view; bold below 0.05.}
\label{tab:main}
\footnotesize\setlength{\tabcolsep}{3pt}
\newcommand{\filtertab}{%
\begin{tabular}[t]{@{}lrrrcr@{}}
\toprule
\multicolumn{6}{@{}l}{\emph{Filters}} \\
Selector & Mean & Rank & Worst & W/T/L & $p$ \\
\midrule
JM-pooled & \textbf{79.72} & 2.4 & 1.49 & 5/2/7 & 0.670 \\
\textbf{DUEL-F} & 79.67 & 2.4 & 1.63 & -- & -- \\
JMI & 77.94 & 5.8 & 5.68 & 9/2/3 & \textbf{0.021} \\
mRMR & 77.35 & 6.9 & 6.67 & 13/0/1 & \textbf{0.005} \\
CMIM & 76.76 & 7.5 & 8.63 & 12/1/1 & \textbf{0.003} \\
NCFS & 76.11 & 8.4 & 10.68 & 13/0/1 & \textbf{0.003} \\
CSFS & 75.99 & 8.5 & 11.22 & 14/0/0 & \textbf{0.002} \\
trace-SFS & 75.99 & 8.8 & 11.29 & 13/1/0 & \textbf{0.003} \\
Soft-CSFS & 75.65 & 8.9 & 12.55 & 14/0/0 & \textbf{0.002} \\
HSIC Lasso & 75.58 & 8.9 & 11.27 & 12/1/1 & \textbf{0.003} \\
RF importance & 75.25 & 9.4 & 13.12 & 13/0/1 & \textbf{0.003} \\
UWDFS & 73.50 & 11.8 & 17.62 & 14/0/0 & \textbf{0.002} \\
WDFS & 72.51 & 12.9 & 18.88 & 14/0/0 & \textbf{0.002} \\
MultiSURF & 71.27 & 12.2 & 34.32 & 14/0/0 & \textbf{0.002} \\
ReliefF & 70.25 & 13.5 & 22.64 & 14/0/0 & \textbf{0.002} \\
Fisher score & 67.15 & 14.7 & 44.79 & 13/0/1 & \textbf{0.003} \\
CAT score & 66.83 & 14.7 & 28.94 & 14/0/0 & \textbf{0.002} \\
L1 logistic & 63.97 & 13.3 & 37.41 & 12/1/1 & \textbf{0.003} \\
\midrule
JM-class$^{\dagger}$ & 77.99 & -- & -- & 10/1/0 & \textbf{0.006} \\
\bottomrule
\end{tabular}}
\newcommand{\hybridtab}{%
\begin{tabular}[t]{@{}lrrrrcr@{}}
\toprule
\multicolumn{7}{@{}l}{\emph{Hybrids}} \\
Selector & Mean & $k$ & Rank & Worst & W/T/L & $p$ \\
\midrule
\textbf{DUEL-H} & \textbf{84.92} & 108 & 4.7 & 4.40 & -- & -- \\
\textbf{DUEL-F} & 84.81 & 108 & 5.1 & 5.27 & 2/11/1 & 0.753 \\
NCFS & 84.74 & 100 & 6.9 & 3.40 & 9/1/4 & 0.482 \\
JM-pooled & 84.70 & 105 & 5.6 & 5.27 & 7/4/3 & 0.459 \\
RF importance & 83.92 & 110 & 9.8 & 5.17 & 10/1/3 & 0.346 \\
HSIC Lasso & 83.82 & 103 & 10.3 & 4.44 & 11/0/3 & 0.118 \\
mRMR & 83.56 & 101 & 9.9 & 8.63 & 10/1/3 & 0.346 \\
JMI & 83.34 & 107 & 12.0 & 4.68 & 12/1/1 & 0.087 \\
MultiSURF & 83.30 & 110 & 12.4 & 6.81 & 12/0/2 & 0.073 \\
CMIM & 82.75 & 104 & 10.7 & 9.56 & 9/2/3 & 0.196 \\
FAST & 82.41 & 107 & 15.5 & 6.32 & 13/0/1 & \textbf{0.007} \\
CSFS & 82.29 & 77 & 13.0 & 11.87 & 11/0/3 & 0.149 \\
trace-SFS & 82.28 & 82 & 12.2 & 14.73 & 11/0/3 & 0.118 \\
Wrapper & 82.20 & 116 & 11.6 & 15.69 & 11/0/3 & 0.346 \\
FCBF & 82.18 & 72 & 12.7 & 8.13 & 12/1/1 & \textbf{0.038} \\
CAT score & 82.04 & 113 & 13.6 & 14.51 & 13/0/1 & \textbf{0.046} \\
WDFS & 81.94 & 105 & 14.5 & 11.24 & 13/0/1 & \textbf{0.015} \\
ReliefF & 81.77 & 112 & 15.6 & 8.33 & 14/0/0 & \textbf{0.003} \\
UWDFS & 81.75 & 104 & 14.8 & 10.00 & 14/0/0 & \textbf{0.003} \\
Fisher score & 81.57 & 107 & 16.1 & 14.39 & 14/0/0 & \textbf{0.003} \\
Soft-CSFS & 81.54 & 79 & 14.0 & 11.87 & 12/0/2 & \textbf{0.029} \\
L1 logistic & 81.10 & 116 & 12.1 & 19.37 & 11/1/2 & 0.087 \\
\midrule
JM-class$^{\dagger}$ & 82.18 & 95 & -- & -- & 8/0/3 & 0.346 \\
\bottomrule
\end{tabular}}
\begin{minipage}[t]{0.455\textwidth}\centering\filtertab\end{minipage}\hfill
\begin{minipage}[t]{0.525\textwidth}\centering\hybridtab\end{minipage}

\smallskip
\raggedright $^{\dagger}$ JM-class ran on 11 datasets (Section~\ref{sec:protocol}); its mean is over these, where
DUEL-F reaches 79.41 and DUEL-H 83.46, and it has no rank.
\end{widetable}

\subsection{Filters}
\label{sec:filters}
The 18 filters that ran on every dataset differ (Friedman test, $\chi^2=116.3$, $p<10^{-15}$). JM-pooled has the
highest mean accuracy over 5 to 60 features, 79.72, and DUEL-F the second, 79.67. The two have the same mean rank
(2.4); DUEL-F wins on 5 datasets, ties on 2 and loses on 7 (Holm $p=0.67$). The registered claim of the highest mean
among the filters is therefore not made. DUEL-F is significantly more accurate than each of the 17 remaining filters
(Holm $p\le 0.021$). The margin is 1.7 points over JMI, the next filter; 3.7 and 4.0 points over CSFS and Soft-CSFS, the two earlier selectors that cluster features before a trace-criterion search, which DUEL-F beats on all 14 datasets; and 1.4 points over JM-class on the 11
datasets where JM-class ran.

Fig.~\ref{fig:filters} adds three descriptive facts. First, the order holds along the whole ranking: at every size
from 2 to 120 features, the mean accuracy of DUEL-F is above that of each filter other than JM-pooled. JM-pooled
has the highest mean at 5, 10 and 40 features and DUEL-F at 20, 60 and 120, and the two never differ significantly
(Holm $p\ge 0.21$). Second, the margin over the others narrows as the list grows: 12, 15, 17, 14, 14 and 7 of the 18
other filters are significantly below DUEL-F at 5, 10, 20, 40, 60 and 120 features, and NCFS, weak with few
features, is within 0.1 point at 120. Third, DUEL-F is never far from the best filter of a dataset: its largest
shortfall is 1.6 points (1.5 for JM-pooled, 5.7 for JMI, more for the others), and it is within one point of the
best filter on 12 of the 14 datasets, as JM-pooled is; no other filter is on more than 5.

\begin{widefigure}
  \centering
  \includegraphics[width=\textwidth]{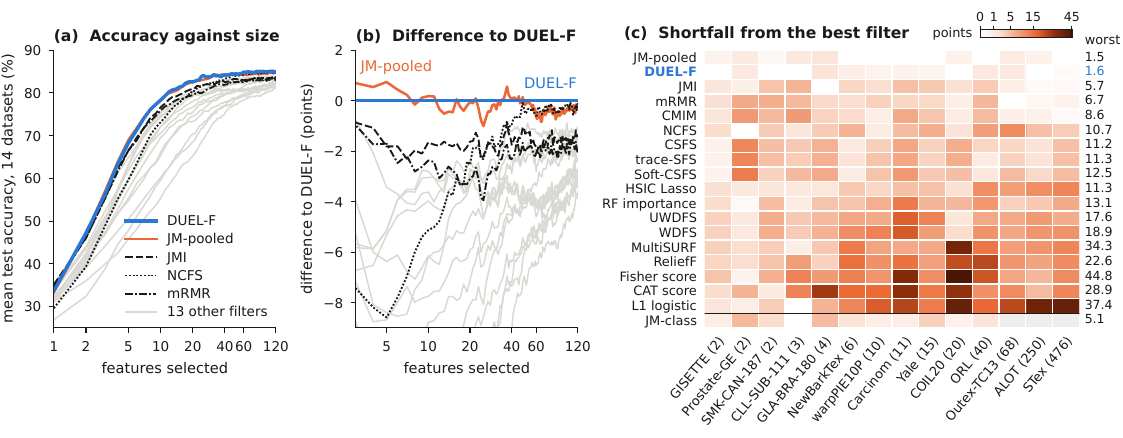}
  \caption{Filters on the 14 held-back datasets. (a) Mean test accuracy against the number of selected features for
  the 18 filters that ran everywhere. (b) The same curves as differences to DUEL-F. (c) Shortfall of each filter
  from the best filter of each dataset (mean over 5 to 60 features); datasets are ordered by their number of
  classes, given in brackets; the last column is the largest shortfall of the row; grey cells: not run.}
  \label{fig:filters}
\end{widefigure}

\subsection{Hybrids}
\label{sec:hybrids}
The 22 hybrids that ran on every dataset differ as well ($\chi^2=80.7$, $p<10^{-8}$). DUEL-H has the highest mean
accuracy, 84.92, and the best mean rank (4.7), so the registered claim holds: DUEL-H has the highest mean accuracy
among the hybrids. It is significantly more accurate than 8 of the 22 other hybrids (FAST, FCBF, the CAT score, WDFS,
UWDFS, ReliefF, the Fisher score and Soft-CSFS; Holm $p\le 0.046$) and cannot be told apart from the 14 others. The
top is tight: DUEL-F's ranking, NCFS and JM-pooled, each with rule B1, are within 0.23 point of DUEL-H. Rule B1 keeps
long lists, 108 features on average for DUEL-H.

The registered sensitivity analysis shows how much the size rule matters (Fig.~\ref{fig:hybrids}a). At the size of
the highest cross-validated accuracy, DUEL-H again has the highest mean (84.09, with 61 features) and is
significantly above 7 hybrids, but 21 of the 22 hybrids are less accurate than with B1, DUEL-H by 0.8 point and the
wrapper by 2.5. FCBF and FAST at their own sizes are 3.0 and 2.7 points below DUEL-H (Holm $p\le 0.002$). On the
twelve texture banks taken one by one, DUEL-H is above the median of the other hybrids on 8, equal on 2 and below on
2, both ResNet-50 banks (Supplementary Section~S6).

\begin{widefigure}
  \centering
  \includegraphics[width=\textwidth]{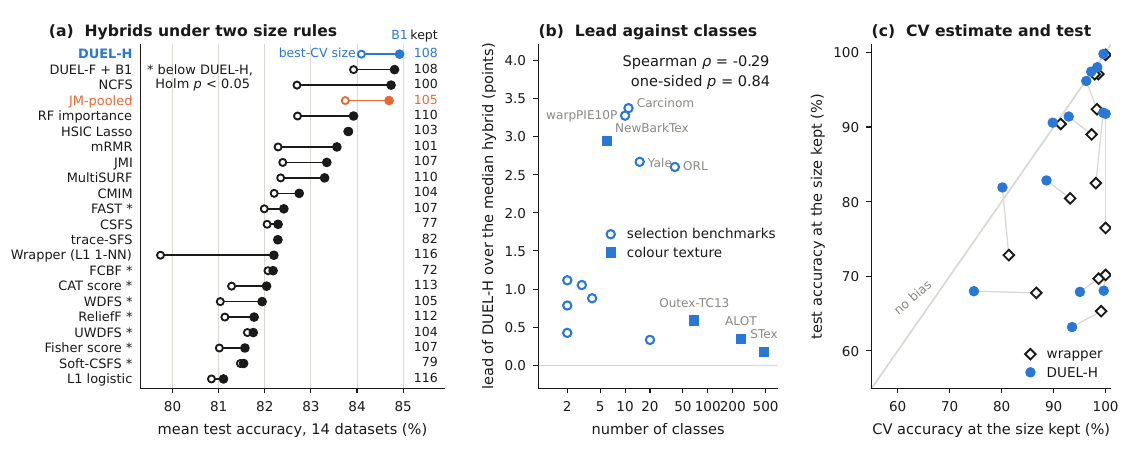}
  \caption{Hybrids on the 14 held-back datasets. (a) Mean test accuracy of the 22 hybrids with the registered size
  rule B1 (filled) and at the size of the highest cross-validated accuracy (open), with the mean number of features
  that B1 keeps; a star marks the hybrids significantly below DUEL-H. (b) The registered prediction: lead of DUEL-H
  over the median of the other 21 hybrids against the number of classes. (c) Exploratory: cross-validated accuracy on
  the training part against test accuracy, both at the size kept by B1; one pair of points per dataset.}
  \label{fig:hybrids}
\end{widefigure}

\subsection{Where the accuracy comes from}
\label{sec:components}
Table~\ref{tab:parts} gathers what the registered comparisons and the development ablations say about each part of
DUEL.

\begin{table}[t]
\centering
\caption{Effect of each part of DUEL: change of the mean accuracy (points) when the part is changed. \emph{Top}:
registered held-back comparisons (Table~\ref{tab:main}; $p$ as there). \emph{Bottom}: development data, one part
changed in DUEL-F (15 configurations, mean over 5 to 60 features), with the change on the worst dataset.}
\label{tab:parts}
\footnotesize
\begin{tabular}{@{}p{0.60\columnwidth}rr@{}}
\toprule
\emph{Held-back data} & Change & $p$ \\
\midrule
JM bound, no partner term (JM-pooled) & $+$0.06 & 0.67 \\
The same with class covariances (JM-class)$^{\dagger}$ & $-$1.42 & 0.006 \\
No pair starts (DUEL-F ranking with B1) & $-$0.11 & 0.75 \\
Classifier ranks the candidates (wrapper) & $-$2.73 & 0.35 \\
Best cross-validated size instead of B1 & $-$0.83 & -- \\
\midrule
\emph{Development data} & Change & Worst \\
\midrule
No saturation (sum of the accounts) & $-$4.51 & $-$8.7 \\
JM bound instead of Eq.~\eqref{eq:pairerror} & $-$0.01 & $-$0.4 \\
Correlations at full strength ($s=1$) & $-$1.31 & $-$6.9 \\
Correlations ignored ($s=0$) & $-$1.23 & $-$3.3 \\
Analytic shrinkage intensity & $-$0.42 & $-$1.2 \\
No partner term & $-$2.65 & $-$23.3 \\
\bottomrule
\end{tabular}

\smallskip
\raggedright $^{\dagger}$ On the 11 datasets where JM-class ran.
\end{table}

\paragraph{Saturation} It is the part that matters most. On development data, replacing the pair errors by the sum
of the accounts cost 4.5 points. The held-back standing of the selectors without it points the same way: the
aggregate criteria of the trace family are 3.7 to 4.0 points below DUEL-F, and the worst-pair criteria WDFS and
UWDFS 6.2 to 7.2 points.

\paragraph{The covariance estimate} JM-class uses class covariances where JM-pooled uses DUEL's estimate, and it is
1.4 points below DUEL-F where it ran (Holm $p=0.006$). On development data, both extremes of the correlation
strength lost 1.2 to 1.3 points. Among fifteen JM versions tried there, and leaving madelon aside, the eight whose
covariance is shrunk were within 0.5 point of DUEL-F on average, while the textbook pooled version lost 1.5 points
and the version with plain class covariances 5.1 (Supplementary Section~S4).

\paragraph{The form of the bound and the partner term} JM-pooled differs from DUEL-F in exactly these two parts,
and the two selectors tie. An exploratory equivalence analysis supports the tie: the mean difference is $-0.06$
point with a 90\,\% confidence interval of $[-0.30,+0.19]$, and two one-sided tests reject a difference of 0.5 point
or more ($p=0.003$) \cite{lakens2017equivalence}, though not one of 0.25 point ($p=0.09$). The two rankings share 65
to 71\,\% of their first 5 to 60 features, against 11 to 21\,\% for DUEL-F and the information-based filters, and
JM-pooled, like DUEL-F, is significantly more accurate than each of the 17 other filters (Holm $p\le0.020$;
Supplementary Section~S8). Since the form of the bound alone changed nothing on development data ($-0.01$ point), the
simplest reading is that the partner term added nothing here. It was worth 2.65 points on development data, but
almost all of it on madelon, an artificial dataset built on feature interactions; no held-back dataset is of that
kind.

\paragraph{Pair starts} They made no measurable difference. DUEL-H is 0.11 point above DUEL-F's ranking with the
same size rule (2 wins, 11 ties, 1 loss; Holm $p=0.75$), and the two lists are identical in 48 of the 62 runs.

\subsection{Number of classes}
\label{sec:classes}
The registered prediction is not supported (Fig.~\ref{fig:hybrids}b). The lead of DUEL-H over the median of the
other hybrids does not grow with the number of classes: the Spearman correlation is $-0.29$ (one-sided $p=0.84$).
The lead is positive on all 14 datasets, from 0.2 to 3.4 points. Its five largest values, 2.6 to 3.4 points, belong
to datasets with 6 to 40 classes; it is 0.4 to 1.1 points with 2 to 4 classes and 0.2 to 0.6 with 68 to 476.

\subsection{The classifier's role and its cross-validated estimate}
\label{sec:cv}
The wrapper lets the classifier rank every candidate at every step. With rule B1 it is 2.7 points below DUEL-H,
which wins on 11 datasets and loses on 3, but the difference is not significant (Holm $p=0.35$); at the size of its
highest cross-validated accuracy it is 4.4 points below (Holm $p=0.013$).

An exploratory look at the cross-validation curves explains why (Fig.~\ref{fig:hybrids}c). At the size it keeps,
the wrapper's cross-validated accuracy exceeds its test accuracy by 13.6 points on average, DUEL-H's by 8.3, and the
wrapper's excess is the larger on 13 of the 14 datasets. Development data had shown the same order: the excess grew
from 1.4 points for DUEL-H to 3.0--3.3 points when the classifier picked among the 5 or 10 best candidates of each
step and 3.5--4.3 points for wrappers, with no gain in test accuracy (Supplementary Section~S4).

The same figure shows a limit that applies to every selector, DUEL included. A ranking built with all the training
labels makes the cross-validated accuracy along it optimistic \cite{ambroise2002selection}. For DUEL-H the excess
has a median of 3.6 points and reaches 27 to 32 points on the three microarray datasets with 54 to 93 training
samples; for the other ranking-based hybrids its mean lies between 2.4 and 9.4 points. The curve serves to choose a
size, and rule B1 does so better than its maximum; it is not an estimate of accuracy, which needs an outer loop.

\subsection{Other classifiers}
\label{sec:otherclf}
An exploratory reading of the saved rankings with nine other classifiers, from two other nearest-neighbour rules to
LDA, linear and kernel SVMs and a random forest (Supplementary Section~S10), leaves the order of the filters in place.
Under each classifier, DUEL-F and JM-pooled have the two highest mean accuracies over 5 to 60 features, and DUEL-F
leads the best of the other filters by 1.6 to 3.3 points, except under naive Bayes (0.2 point). When the classifier
chooses the size itself, DUEL-H and DUEL-F's ranking are again the first two hybrids with the nearest class mean and
with LDA, but not with naive Bayes. LDA was more accurate than the L1 1-NN with every ranking that ran on all
datasets, by 2.4 points with DUEL-F's, and more accurate still with all the features on the four datasets where it
could be fitted: for such a classifier, the selection gives a short list rather than accuracy.

\subsection{Cost}
\label{sec:cost}
The run used a laptop with an Intel Core Ultra 9 185H processor and an NVIDIA RTX 2000 Ada graphics card; it was
allowed 3 of the card's 8\,GB. On the graphics card, selection took a median of 0.7\,s per run for DUEL-F and 2.2\,s for DUEL-H.
Fifty-nine of the 1,420 runs, from 11 selectors, exceeded the 3\,GB and were rerun on the processor, as the protocol
prescribed. They include DUEL on the handcrafted banks of STex and ALOT, where the running sum of partner terms
alone takes 2.7\,GiB on STex: DUEL-F needed 42 minutes on STex and 15 on ALOT. JM-pooled, which has no such sum, ran
in 36\,s on STex on the graphics card (Supplementary Section~S7).

\section{Discussion}
\label{sec:discussion}

\paragraph{What the comparison supports}
Two selectors stand apart among the filters, DUEL-F and JM-pooled. What they share is one saturating error account
per class pair, averaged over the pairs, on a pooled covariance with halved correlations; what separates them, the
form of the bound and the partner term, made no difference. Without the saturation, or with class covariances, the
same family of criteria is clearly less accurate. We therefore read the result as support for a principle and an
estimate, not for every part of DUEL. The principle is thirty years old in remote sensing
\cite{bruzzone1995extension,bruzzone1998simple}; the estimate is what made it work for a nearest-neighbour rule with
thousands of features, and at a hundred thousand class pairs, where the class-covariance version could not run.
Selectors of this kind are absent from current benchmark lists \cite{bommert2020benchmark}; on these data each of
the two was significantly more accurate than the 17 other filters (a registered result for DUEL-F, an exploratory
one for JM-pooled).

\paragraph{What it does not support}
We expected the advantage of pair accounts to grow with the number of classes. It did not, and the lead was already
present with two classes, where a single account remains and only the estimate distinguishes DUEL from an aggregate
criterion. With 250 and 476 classes the hybrids hardly differ: the median hybrid reaches 97.1 and 90.4\,\%, DUEL-H
97.4 and 90.6\,\%. The
partner term and the pair starts were designed for features that separate classes only jointly. Development data
contained one such dataset; the held-back data contained none, and both parts were neutral there. They are an
insurance whose premium is memory, which the cost analysis makes visible. For dense descriptor banks, the
configuration without the partner term is as accurate and much lighter.
Nor does the hybrid lead on every dataset. Among the fourteen held-back datasets, it is below Soft-CSFS on two,
Outex-TC13 and STex. An exploratory run on the 19,695-feature bank used in \cite{alimoussa2022chmcs},
with six texture datasets that include these two (Supplementary Section~S9), repeated this order with another
descriptor: DUEL-F again had the highest accuracy with few features on the four larger datasets, but at the
cross-validated size DUEL-H was below Soft-CSFS on five datasets out of six (91.2 against 92.2\,\% on average), and
it did not lead under the size rule of that work either. Dataset by dataset, a paired test establishes this
difference on STex only; its cause is not established.

\paragraph{Lessons for evaluation}
Three observations do not depend on DUEL. The size rule changed the accuracy of 21 hybrids out of 22, by up to
2.5 points, so a rule given to one method only would bias a comparison; on development data, B1 alone raised CMIM
by 2.5 points. The classifier's cross-validated accuracy along a ranking is not an accuracy estimate, least of all
when the classifier itself drove the selection. And a tie can be found only if the nearest relative is run with the
same care. The best JM version with class covariances was 1.4 points below DUEL-F, and the textbook versions had
lost 1.5 to 5.1 points on development data: a comparison limited to them would have shown a clear win.

\paragraph{Limitations}
The registered comparison uses one classifier, the L1 1-NN. The nine others of Section~\ref{sec:otherclf} were
added after the results were known, only three of them chose the size themselves, and under naive Bayes DUEL was not
among the leading hybrids. The accounts model each class by its mean and a common covariance, so classes made of several clusters are
served less well: on synthetic data with sixteen clusters per class, JMI recovered more of the relevant features
than DUEL-F (Supplementary Section~S4). The correlation strength is an empirical constant. With the partner term,
memory grows with the number of pairs times the number of features. With fourteen datasets, no difference
below 2.5 points between two hybrids reached significance, which leaves 14 of the 22 comparisons of DUEL-H
inconclusive. Two held-back datasets had
served in a pilot with eight competitors, the competitors ran with published settings and not tuned ones, and the
protocol, although fixed and checksummed before the run, was not deposited with an independent registry.

\section{Conclusion}
\label{sec:conclusion}

DUEL selects features for a nearest-neighbour classifier by keeping one saturating error account per class pair and
spending each new feature where pairs are still confused, with separations estimated from a pooled covariance whose
correlations are halved. In a comparison fixed in advance and run once on fourteen held-back datasets, its hybrid
version had the highest mean accuracy of 22 hybrids, significantly above 8 of them, and its filter version was
significantly more accurate than 17 of 18 other filters. The filter tied with a Jeffries--Matusita selector given
the same covariance estimate, two of DUEL's parts made no measurable difference, and the predicted growth of its
lead with the number of classes did not occur. What the data support is narrower and, we think, more useful than
the method as designed: for nearest-neighbour classification in high dimension, pairwise saturating error bounds on
a half-shrunk pooled covariance are accurate and robust across datasets at the cost of a filter, and they deserve a
place among the baselines of selection studies. Extending the accounts to classes with several clusters, matching
them to other classifiers and estimating the correlation strength from the data are left for future work.

\backmatter

\bmhead{Supplementary information}
The supplementary sections (S1 to S10) and tables cited in the text are in the supplementary material, an ancillary file of this arXiv record.

\section*{Statements and Declarations}

\bmhead{Competing interests}
The authors have no competing interests to declare that are relevant to the content of this article.

\bmhead{Funding}
This research did not receive any specific grant from funding agencies in the public, commercial, or not-for-profit
sectors.

\bmhead{Ethics approval and consent to participate}
Not applicable: the study uses only public benchmark datasets.

\bmhead{Consent for publication}
Not applicable.

\bmhead{Data availability}
All datasets are public: the colour texture benchmarks from their distributors
\cite{ojala2002outex,porebski2014newbarktex,kwitt2011stex,burghouts2009material}, the development image sets
\cite{caputo2005class,kather2016multi,backes2012color} and the numerical sets from the UCI and scikit-feature
repositories \cite{kelly2023uci,li2017feature}. The descriptor files computed from them are not distributed; the code
release documents their format and how they were built.

\bmhead{Materials availability}
Not applicable.

\bmhead{Code availability}
The code of DUEL and of every competitor, the protocol of the held-back run with its checksums and its record of changes, every result of the run (each selector, dataset, replicate and size) and the results of the exploratory analyses of Supplementary Sections S9 and S10 are available at \url{https://github.com/medalimoussa/duel-fs} under the MIT licence.

\bibliography{refs}

\end{document}